\documentclass{article}
\PassOptionsToPackage{preprint}{iclr2027_conference}
\def\includesupplement{}
\usepackage[T1]{fontenc}
\usepackage{iclr2027_conference,times}
\usepackage{graphicx}
\usepackage{placeins}
\usepackage{float}
\usepackage{amsthm}

\usepackage{amsmath,amsfonts,bm}

\def\eqref#1{equation~\ref{#1}}

\def\1{\bm{1}}

\DeclareMathAlphabet{\mathsfit}{\encodingdefault}{\sfdefault}{m}{sl}
\SetMathAlphabet{\mathsfit}{bold}{\encodingdefault}{\sfdefault}{bx}{n}

\newtheorem{proposition}{Proposition}
\newcommand{\norm}[1]{\left\lVert #1\right\rVert}

\usepackage{hyperref}
\usepackage{url}
\usepackage{xcolor}
\definecolor{revisionBlue}{HTML}{165591}
\ifdefined\markmanuscriptchanges
  \newcommand{\revAddColor}{\color{revisionBlue}}
  
  \newcommand{\revMoveColor}{\color{revisionBlue}}
\else
  \newcommand{\revAddColor}{}
  
  \newcommand{\revMoveColor}{}
\fi
\DeclareRobustCommand{\revAdded}[1]{{\revAddColor #1}}
\DeclareRobustCommand{\revChanged}[1]{{\revChangeColor #1}}
\DeclareRobustCommand{\revMoved}[1]{{\revMoveColor #1}}
\title{FedHVLN: Bridging Heterogeneous Models for Federated Vision-Language Navigation}

\newcommand{\authornamebox}[1]{%
  \makebox[\dimexpr.5\textwidth-2\tabcolsep-.1pt\relax][l]{#1}}
\DeclareRobustCommand{\authoremail}[1]{{\hypersetup{hidelinks}\href{mailto:#1}{#1}}}
\author{%
  \authornamebox{Tengteng Zhu}\\
  Beijing Institute of Technology
  \And
  \authornamebox{Can Liu}\\
  Central University of Finance and Economics
  \AND
  \authornamebox{Feng Liang \& Xiaolin Wen}\\
  Nanyang Technological University
  \And
  \authornamebox{Kai Yin}\\
  Xi'an University of Electronic Science\\
  and Technology
  \AND
  \authornamebox{Hao Wang\thanks{Corresponding authors:
    Yong Wang (\authoremail{yong-wang@ntu.edu.sg}) and
    Hao Wang (\authoremail{hwang9@stevens.edu}).}}\\
  Stevens Institute of Technology
  \And
  \authornamebox{Yong Wang\footnotemark[1]}\\
  Nanyang Technological University
}
\ificlrpreprint
  \hypersetup{pdfauthor={Tengteng Zhu, Can Liu, Feng Liang, Xiaolin Wen, Kai Yin, Hao Wang, Yong Wang}}
\fi

\begin{document}

\maketitle

\begin{abstract}
Federated vision-language navigation (VLN) trains agents from private environments, but averaging native models requires matching parameter shapes. We introduce FedHVLN, which shares compatible language-side modules while retaining each client's navigator. Four stages train a human-instruction encoder and transformation, a federated Speaker that turns local route context into pseudo-instructions, a feature generator aligned with human features, and pseudo-instruction navigation. Clients upload only the shared modules designated at each stage; inference uses the human-instruction path. On the Room-to-Room (R2R) validation split (1,021 held-out instructions from 56 previously seen environments), the mixed federation reaches a 64.45\% success rate (SR) and a 61.69\% success weighted by path length (SPL). \revChanged{At the end of the matched training runs, cross-width sharing outperforms within-width sharing by 3.134 percentage points in pooled SR and 3.225 points in pooled SPL.} Both evaluated subsets have positive point differences on all five navigation metrics, although exploratory scene-resampling intervals for the compact-model subset include zero. \revAdded{Across 2,349 human instructions in 11 previously unseen environments, the mixed federation also achieved higher SR and SPL than both FedVLN baselines, before and after pre-exploration on local routes.}
\end{abstract}

\section{Introduction}
\label{sec:introduction}

Vision-language navigation (VLN) requires an embodied agent to follow natural-language instructions using visual observations of its surroundings~\citep{anderson2018r2r}.
Learning from navigation experience across different environments can help agents operate beyond a single location.
However, observations and trajectories collected in private environments can contain sensitive information, limiting the sharing of these data for centralized training.
Federated VLN enables clients to learn collaboratively by sharing model updates while keeping their navigation data local~\citep{zhou2022fedvln}.

Deployment introduces a further requirement: navigation models must fit the computational and memory capacities of the devices that run them~\citep{qin2025walk}.
These capacities differ across devices, motivating compact models for constrained hardware and larger models for hardware with greater resources~\citep{diao2021heterofl}.
Extending federated VLN to these devices therefore requires clients with different model sizes to learn collaboratively.
Such models can have incompatible parameter shapes, preventing direct parameter averaging across clients.
This raises the central question of how to share navigation knowledge across models adapted to different hardware budgets.

Existing federated VLN methods aggregate or fuse corresponding model parameters to share knowledge across clients.
FedVLN shares language-encoder parameters when adapting agents to new environments, while pFedNavi personalizes client models through layer-wise parameter fusion~\citep{zhou2022fedvln,yang2026pfednavi}.
\textbf{These operations require compatible parameter shapes, preventing direct aggregation across models with different hidden or embedding dimensions.}

\noindent\begin{minipage}{\linewidth}
An alternative is to transfer knowledge by matching model predictions, which does not require matching parameter shapes~\citep{lin2020feddf}.
However, direct prediction matching requires common inputs and corresponding output meanings.
\textbf{Independently collected trajectories in private environments do not by themselves provide common navigation inputs for comparing predictions.}
In the VLN setting considered here, an agent selects its next movement from the viewpoints reachable from its current location.
\textbf{Because candidate destinations vary across navigation states and environments, the same output position can refer to different movements across clients.}
\end{minipage}

FedMRL offers a close architectural precedent: it couples heterogeneous local models to an aggregated auxiliary model through client-private projectors~\citep{yi2024fedmrl}.
Its original image-classification task predicts a class for each input.
In VLN, an action changes the agent's next observation and available viewpoints; FedHVLN therefore uses shared instruction features to condition each client's history-dependent navigation policy and trains them through local navigation rollouts.

\begin{figure}[t]
    \centering
    \includegraphics[width=\linewidth]{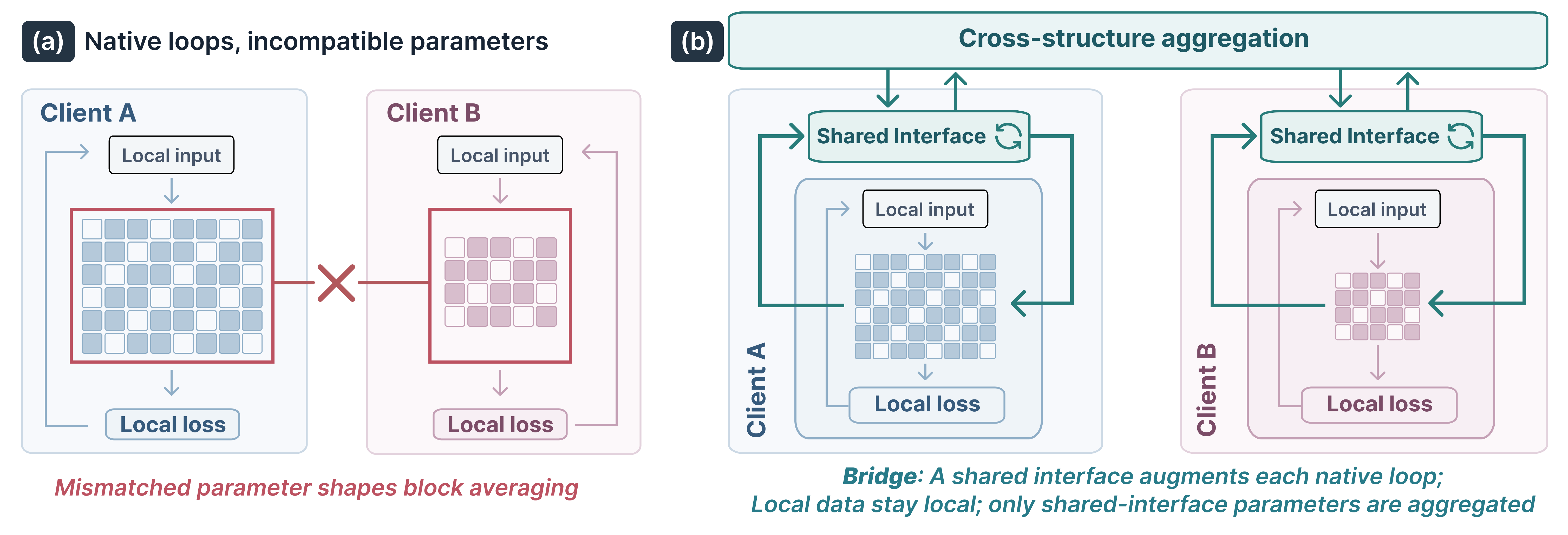}
    \caption{Motivation and design of FedHVLN.
    (a) Different native parameter shapes prevent direct averaging across model structures.
    (b) Each client keeps its local input--navigator--loss training loop and attaches a compatible language module to the input-side representation.
    The local navigation loss trains both the native navigator and this module; only the module's parameters are aggregated across structures.
    Local navigation data remain on the clients.}
    \label{fig:fedhvln_concept}
\end{figure}
\FloatBarrier

Although clients navigate different environments, their models all need to interpret language instructions.
We introduce \textbf{FedHVLN}, which integrates structurally compatible language-side modules with each client's native VLN model, as illustrated in Figure~\ref{fig:fedhvln_concept}.
The server aggregates only the modules designated at each stage, allowing clients to share language-side updates even when their native VLN parameters have incompatible shapes.
Annotated clients obtain a pseudo-instruction by passing local scene--route context through the fixed Speaker; for generator alignment, trainable $G$ processes this generated text while fixed $E$ processes its paired human instruction, without requiring common navigation inputs across clients.
The resulting instruction features enter the client's language module, while its visual module and native VLN decoder learn navigation decisions from local supervision, without matching action outputs across environments.
Four chronological stages establish the human-instruction path $E\rightarrow D$, federate the Speaker, align $G$ with $E$, and use pseudo-instructions to update the local VLN, $G$, and $D$.
At inference, human instructions follow $E\rightarrow D$; native VLN updates and navigation data remain local throughout.

We evaluate FedHVLN on the Room-to-Room (R2R) benchmark~\citep{anderson2018r2r} using two navigator configurations with different hidden and embedding dimensions.
In a heterogeneous federation containing both configurations, FedHVLN achieves a success rate (SR) of 64.45\% and a success weighted by path length (SPL) of 61.69\% over 1,021 validation instructions, demonstrating joint training and navigation with incompatible native parameter shapes.
In homogeneous federations using either configuration, FedHVLN outperforms matched FedVLN baselines on all five reported navigation metrics.
\revAdded{In previously unseen R2R environments, the mixed-width federation also outperforms both FedVLN baselines on SR and SPL, both on arrival and after local pre-exploration with generated instructions.}

The main contributions of this work are as follows:
\begin{itemize}
    \item[$\bullet$] \textbf{Federated learning across heterogeneous VLN models.}
    Building on the shared-auxiliary-model pattern, FedHVLN trains compatible instruction features through local navigation and integrates them into policies that act on changing observations and candidate viewpoints.
    Its stage-specific shared modules serve navigators with incompatible native parameter shapes, while each client's private projection adapts their features to its native language-module width.
    \item[$\bullet$] \textbf{Empirical validation in heterogeneous and homogeneous federations.}
    On R2R, we demonstrate joint training and navigation in a federation containing two structurally incompatible model configurations.
    In matched homogeneous comparisons, FedHVLN improves all five reported navigation metrics over FedVLN for both configurations, showing that its benefits extend beyond accommodating model heterogeneity.
\end{itemize}

The remainder of this paper is organized as follows.
Section~2 reviews related work on federated navigation and heterogeneous knowledge sharing.
Section~3 presents FedHVLN, including the problem formulation, shared representation learning, and federated training procedure.
Section~4 presents the experimental evaluation and analysis.
\revChanged{Sections~5 and 6 discuss limitations and conclude the paper.}

\section{Related Work}
\label{sec:related_work}

\paragraph{Federated Vision-Language Navigation.}

Existing federated VLN methods enable collaborative learning across private environments while adapting navigation models to local conditions.
FedVLN aggregates locally trained model parameters and shares language-encoder parameters when adapting agents to new environments~\citep{zhou2022fedvln}.
pFedNavi personalizes client models through layer-wise parameter fusion~\citep{yang2026pfednavi}, while FedNASP adjusts the degree of personalization at each navigation step using a shared backbone~\citep{yang2026fednasp}.
These approaches address differences in navigation environments and contexts, but their parameter-sharing mechanisms require the shared components to have compatible parameter shapes.
When clients use navigation models with different hidden or embedding dimensions, the corresponding native parameters cannot be directly averaged.

\paragraph{Heterogeneous Model Aggregation.}

Several federated learning methods accommodate heterogeneous models by establishing correspondence between model components or transferring knowledge through predictions.
FedMA matches hidden units before aggregating model parameters~\citep{wang2020fedma}, while HeteroFL, FedRolex, ScaleFL, and FIARSE train differently sized submodels of a shared global network~\citep{diao2021heterofl,alam2022fedrolex,ilhan2023scalefl,wu2024fiarse}.
FedDF instead transfers knowledge by matching ensemble predictions on shared unlabeled or generated server inputs~\citep{lin2020feddf}.
Applying prediction matching to VLN requires common navigation inputs and corresponding action meanings.
Independently collected trajectories in private environments do not by themselves provide these common inputs, and candidate-action meanings vary across navigation states~\citep{zhou2022fedvln}.
Another line of work connects heterogeneous models through shared representations or auxiliary components, which we discuss next.

\paragraph{Representation-Based Knowledge Sharing.}

FedProto and FedTGP share class prototypes~\citep{tan2022fedproto,zhang2024fedtgp}, while FedGH trains a shared prediction head~\citep{yi2023fedgh}.
FedGen and FedCG use generators to transfer knowledge through synthetic features~\citep{zhu2021fedgen,wu2022fedcg}, and GeFL-F combines a common feature extractor with feature generation~\citep{kang2026gefl}.
\revChanged{FedMRL couples a shared model to each local model through a private projector, fuses their features, and trains both classification heads against the same class label~\citep{yi2024fedmrl}. In navigation, the correct action depends on progress along the route, and a candidate viewpoint can occupy different indices at different locations~\citep{zhou2022fedvln}. FedHVLN therefore shares how to interpret an instruction while each navigator scores the viewpoints available in its own environment.}
Client-specific projections feed the resulting instruction features into each native navigator, which combines them with visual observations and navigation history to select actions.
Local navigation losses train the shared language modules, allowing clients to contribute navigation knowledge without requiring their action indices to have the same meanings across environments.

\section{FedHVLN}
\label{sec:method}

\begin{figure}[!t]
  \centering
  \includegraphics[width=\linewidth]{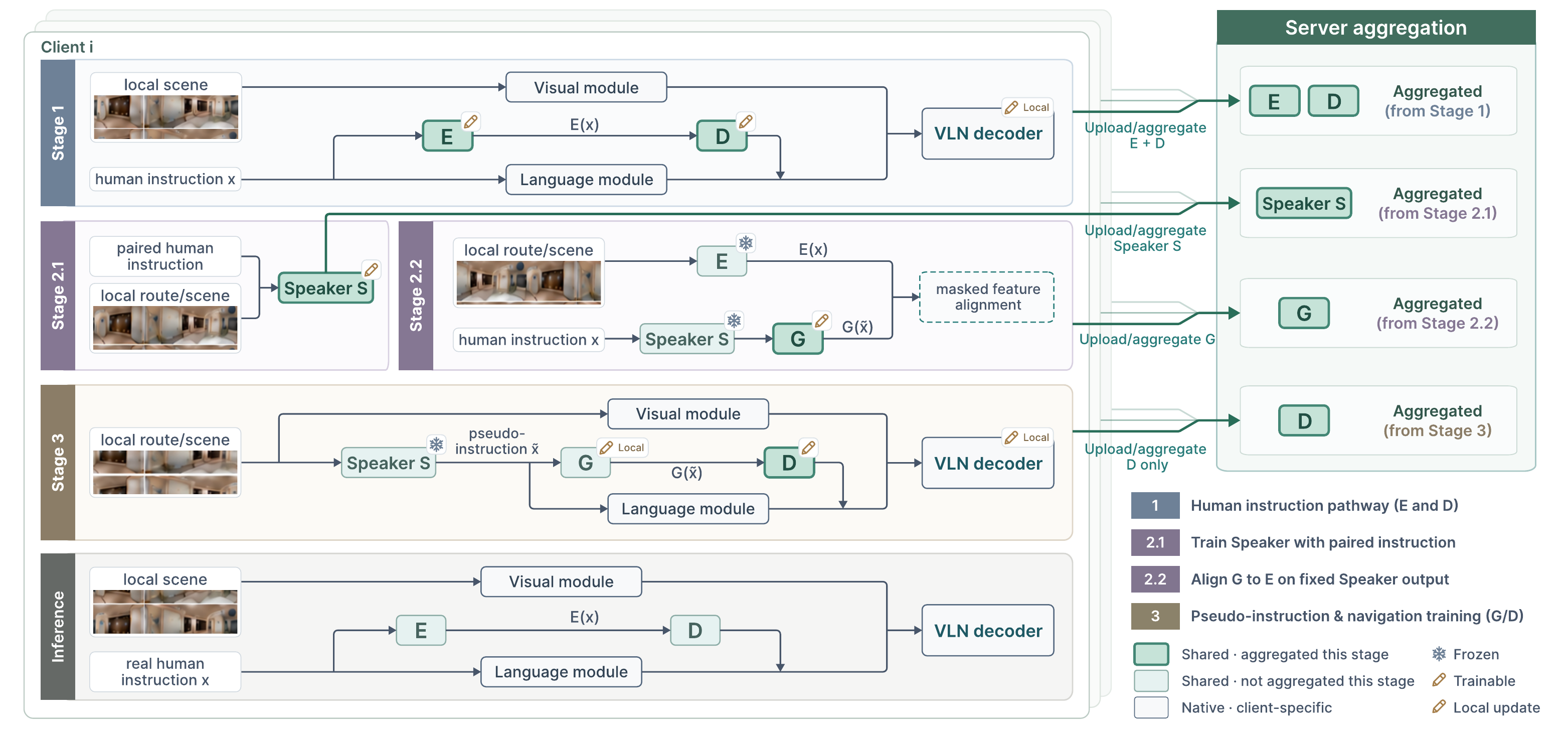}
  \caption{Four-stage FedHVLN training and inference. Stage~1 updates the local VLN, $E$, and $D$, uploading $E$ and $D$. Stage~2.1 trains and aggregates the Speaker on local scene--instruction pairs. In Stage~2.2, a fixed Speaker describes a local scene or route; $G$ processes its pseudo-instruction and is trained toward the fixed $E$ representation of the paired human instruction, with only $G$ uploaded. Stage~3 updates the local VLN, $G$, and $D$ on pseudo-instruction--route pairs, uploading only $D$. The output of $D$ is projected locally to the native language width. Arrows to the server mark uploads and aggregation; inference uses the human $E\!\rightarrow\!D$ path.}
  \label{fig:fedhvln_framework}
\end{figure}

FedHVLN lets clients with structurally different vision-language navigation (VLN) models learn through compatible language-side parameters. Figure~\ref{fig:fedhvln_framework} shows four training stages and the real-instruction inference path. We define the local navigation task and the interface between shared and native modules, then describe the data, optimization, and communication in each stage.

\subsection{Problem Setup}

Let $\mathcal K$ be the client set and $s(k)$ the native model configuration used by client $k$. Its parameters $\theta_k=(\theta_k^{\mathrm{vis}},\theta_k^{\mathrm{lang}},\theta_k^{\mathrm{dec}})$ comprise a visual module, a language module, and a VLN action decoder. At step $t$, the local policy scores the candidate viewpoints $\mathcal A_{k,t}$ using the instruction, observation history $o_{1:t}$, and previous actions $a_{<t}$. The candidate set and the meaning of an action index depend on the current state. Native hidden and embedding widths can differ across configurations, so the corresponding $\theta_k$ tensors cannot be averaged across clients.

Client $k$ retains local route and scene context $\mathcal R_k$. Annotated clients $\mathcal K_{\mathrm{hum}}\subseteq\mathcal K$ also have paired examples $\mathcal D_k^{\mathrm{hum}}=\{(c,\tau,x)\}$, where $c$ is the local scene-graph or route context, $\tau$ is the route, and $x$ is its human instruction. Other local routes need not have a human instruction. The objective is to improve each client's instruction-following policy using these local data while exchanging only compatible model parameters. Instructions, scene graphs, observations, routes, and action predictions remain on their clients.

\subsection{Local Navigator and Shared Language Interface}

The shared modules are an auxiliary instruction encoder $E$, a language transformation $D$, a Speaker $S$, and a feature generator $G$. The transformation $D$ is distinct from the native VLN action decoder. $E$ and $G$ produce contextual instruction features with common width $d_c$, and $D$ transforms either feature sequence. For client $k$, a local projection $P_k$ maps the output of $D$ to the width required by its native language module. We include $P_k$ in $\theta_k^{\mathrm{lang}}$: it is trained with the local navigator and is never uploaded. Thus one common $D$ can provide auxiliary context to language modules with different native widths.

For a human instruction $x$, the auxiliary path is $x\rightarrow E(x)\rightarrow D(E(x))\rightarrow P_k(D(E(x)))$. A pseudo-instruction $\tilde x=S(c)$ is text generated by the Speaker from local scene--route context $c$; its path is $\tilde x\rightarrow G(\tilde x)\rightarrow D(G(\tilde x))\rightarrow P_k(D(G(\tilde x)))$. In either case, the projected features enter the native language module alongside the instruction. The local visual module processes observations, and the native VLN decoder combines visual and language states with navigation history to choose the next viewpoint. No cross-client action predictions are matched.

\subsection{Stage 1: Human-Instruction Navigation}

For $(c,\tau,x)\in\mathcal D_k^{\mathrm{hum}}$, the human instruction enters both the native language module and $E$. The transformed, locally projected $D(E(x))$ supplies auxiliary language context while the client navigates along $\tau$. Teacher-forced imitation, sampled reinforcement learning, and non-padding token prediction jointly train $(\theta_k,E,D)$. We use the same loss form for the human and later pseudo-instruction navigation stages:
\begin{equation}
  \mathcal L_{k,\mathrm{nav}}^{(q)}
  =\lambda_q\mathcal L_{k,\mathrm{ML}}^{(q)}
   +\mathcal L_{k,\mathrm{RL}}^{(q)}
   +0.05\mathcal L_{k,\mathrm{tok}}^{(q)},
  \qquad (\lambda_1,\lambda_3)=(0.2,0.6),
  \label{eq:fedhvln_navigation_loss}
\end{equation}
where $\mathcal L_{\mathrm{ML}}$ is the negative log-likelihood of reference navigation actions, $\mathcal L_{\mathrm{RL}}$ is the sampled navigation policy loss, and $\mathcal L_{\mathrm{tok}}$ is cross-entropy on non-padding instruction tokens. The index $q=1$ denotes human-instruction batches and $q=3$ denotes pseudo-instruction--route batches. The local projection $P_k$, as part of $\theta_k$, receives navigation gradients. After local training, clients upload updates to $E$ and $D$ for aggregation, retaining every native update locally. The resulting $E$ supplies the fixed human-feature target in Stage~2.2, while $D$ initializes the later pseudo-instruction navigation stage.

\subsection{Stage 2.1: Federated Speaker Training}

The Speaker learns to describe local route context before any pseudo-instruction supervises navigation. Each annotated client trains $S$ on $(c,x)$ from its own $\mathcal D_k^{\mathrm{hum}}$, using the human instruction as the sequence-generation target. With $x_t$ denoting its $t$th token, the local Speaker objective is
\begin{equation}
  \mathcal L_{k,\mathrm{spk}}
  =-\sum_{(c,\tau,x)\in\mathcal D_k^{\mathrm{hum}}}
     \sum_{t=1}^{|x|}\log p_S(x_t\mid x_{<t},c).
  \label{eq:fedhvln_speaker_loss}
\end{equation}
Clients upload only $S$ for aggregation, then freeze the common Speaker. It supplies local route-conditioned pseudo-instructions for Stages~2.2 and 3; training pairs and generated text remain local.

\FloatBarrier
\subsection{Stage 2.2: Aligning Generated and Human Features}

For an annotated local pair $(c,\tau,x)$, the fixed Speaker receives the scene or route context $c$ and produces a pseudo-instruction $\tilde x=S(c)$. The trainable generator processes $\tilde x$, whereas the fixed human-instruction encoder processes its paired human instruction $x$. Thus the target is $E(x)$, not $E(\tilde x)$. Let $E(x)\in\mathbb R^{T_x\times d_c}$ and $G(\tilde x)\in\mathbb R^{T_{\tilde x}\times d_c}$ be their high-dimensional deep feature sequences, and let $M_{x,t}$ and $M_{\tilde x,u}$ mark non-padding positions. We pool the two sequences separately:
\begin{equation}
  z_E(x)=\frac{\sum_t M_{x,t}E(x)_t}{\sum_t M_{x,t}},
  \qquad
  z_G(\tilde x)=\frac{\sum_u M_{\tilde x,u}G(\tilde x)_u}{\sum_u M_{\tilde x,u}}.
  \label{eq:fedhvln_pooled_features}
\end{equation}
The local alignment loss is
\begin{equation}
  \mathcal L_{k,\mathrm{align}}
  =\frac{1}{d_c}\left\|z_G(\tilde x)-\operatorname{stopgrad}\!\left(z_E(x)\right)\right\|_2^2.
  \label{eq:fedhvln_alignment}
\end{equation}
Pooling yields two fixed-width vectors even if the human and pseudo-instructions have different lengths; it does not assume token-by-token correspondence. $S$ and $E$ stay fixed, and only $G$ is optimized and uploaded for aggregation. The common $G$ initializes each client's generator in Stage~3, where navigation supervision can further adapt its token-level features locally.

\subsection{Stage 3: Pseudo-Instruction Navigation}

Each client samples routes from its own environment. For a local route context $c$ and route $\tau$, the frozen Speaker generates $\tilde x=S(c)$. The pseudo-instruction enters the native language module and $G$; $D(G(\tilde x))$ is projected by $P_k$ into the local language width. The route provides teacher-forced and sampled navigation supervision through Eq.~\ref{eq:fedhvln_navigation_loss}. The client updates $\theta_k$, its locally retained $G_k$, and $D$, while $E$ and $S$ remain fixed. Only the $D$ update is uploaded and aggregated. Stage~3 therefore begins with the common $G$ learned in Stage~2.2, refines it for each local navigator, and trains $D$ on Speaker-conditioned navigation without exchanging the native VLN or the refined $G_k$.

\subsection{Federated Updates and Inference}

Let $\mathcal C_r^{(q)}$ be the clients participating in round $r$ of stage $q$, and let $n_{k,r}^{(q)}$ be the number of local training examples contributing to client $k$'s update in that round. For a module $M$ designated for upload in the stage, the server applies a local-example-weighted parameter average,
\begin{equation}
  M^{r+1}=\sum_{k\in\mathcal C_r^{(q)}}
  \frac{n_{k,r}^{(q)}}{\sum_{j\in\mathcal C_r^{(q)}}n_{j,r}^{(q)}}M_{k}^{r+1}.
  \label{eq:fedhvln_shared_aggregation}
\end{equation}
The uploaded set is $\{E,D\}$ in Stage~1, $\{S\}$ in Stage~2.1, $\{G\}$ in Stage~2.2, and $\{D\}$ in Stage~3. The server sends each aggregated module to participating clients for the next round or stage. Native $\theta_k$, including $P_k$, and the Stage~3-refined $G_k$ remain local. Algorithm~1 states the complete update and communication order.

\begin{center}
  \begin{minipage}{0.96\linewidth}
  \small\hrule\smallskip
  \textbf{Algorithm 1: Four-stage federated training of FedHVLN}\par\smallskip
  \textbf{Input:} clients $\mathcal K$, annotated pairs $\{\mathcal D_k^{\mathrm{hum}}\}$, local routes $\{\mathcal R_k\}$, native models $\{\theta_k\}$, shared $E,D,S,G$, and rounds $R_1,R_{2.1},R_{2.2},R_3$.\par
  \textbf{Stage 1 -- human-instruction navigation}\par
  \textbf{for} $r=1,\ldots,R_1$: broadcast $(E,D)$; each participating annotated client samples $(c,\tau,x)$, updates $(\theta_k,E,D)$ with Eq.~\ref{eq:fedhvln_navigation_loss}, and uploads $(E,D)$; aggregate both using Eq.~\ref{eq:fedhvln_shared_aggregation}.\par
  \textbf{Stage 2.1 -- Speaker}\par
  \textbf{for} $r=1,\ldots,R_{2.1}$: broadcast $S$; each participating annotated client updates $S$ on $(c,x)$ with Eq.~\ref{eq:fedhvln_speaker_loss} and uploads $S$; aggregate $S$. Freeze the resulting Speaker.\par
  \textbf{Stage 2.2 -- feature alignment}\par
  \textbf{for} $r=1,\ldots,R_{2.2}$: broadcast $G$; for each participating annotated client, obtain $\tilde x=S(c)$, $z_E(x)$, and $z_G(\tilde x)$ with fixed $(S,E)$, update only $G$ using Eq.~\ref{eq:fedhvln_alignment}, and upload $G$; aggregate $G$.\par
  \textbf{Stage 3 -- pseudo-instruction navigation}\par
  Initialize each $G_k$ from aggregated $G$ and keep $(S,E)$ fixed.\par
  \textbf{for} $r=1,\ldots,R_3$: broadcast $D$; each participating client samples local $(c,\tau)$, generates $\tilde x=S(c)$, updates $(\theta_k,G_k,D)$ with Eq.~\ref{eq:fedhvln_navigation_loss}, and uploads only $D$; aggregate $D$ and retain $(\theta_k,G_k)$ locally.\par
  \textbf{Output/inference:} for real human $x$, use local $\theta_k$ and $P_k(D(E(x)))$; perform no upload.\par
  \smallskip\hrule
  \end{minipage}
\end{center}

At inference, the real instruction follows $x\rightarrow E(x)\rightarrow D(E(x))\rightarrow P_k(D(E(x)))$ into client $k$'s adapted language module. Its visual module and native VLN decoder produce actions from local observations and navigation history. The Speaker and $G_k$ are training-only; inference requires neither route generation nor communication with the server.

\section{Experiments}
\label{sec:experiments}

\revChanged{We evaluate collaboration between model widths on matched local data, compare mixed and homogeneous federations, and test how their navigation policies transfer to unseen environments. Controlled comparisons examine the roles of additional routes and the language paths used in training and deployment.}

\subsection{Experimental Setup}

We evaluate on R2R~\citep{anderson2018r2r}, treating its 61 training environments (14,039 human instructions) as clients. The \texttt{val\_seen} validation set has 1,021 held-out instructions from 56 of these environments. Averaged over instructions, we report oracle success rate (OSR) over visited viewpoints, final-viewpoint success rate (SR), success weighted by path length (SPL), coverage weighted by length score (CLS), and normalized dynamic time warping (nDTW). Both models use the same Seq2Seq Listener topology, 512-dimensional visual features, and 128-dimensional angle features. Configuration A (wide) has recurrent and word-embedding widths of 512 and 256; configuration B (compact) uses 256 and 128, respectively, yielding incompatible native tensors. Before observing outcomes, we assign 41 clients to the wide model and 20 to the compact model. Their validation subsets contain 652 instructions in 37 environments and 369 in 19, respectively.

\revChanged{In each synchronous training round, we sample 12 of the 61 clients (about 20\%) without replacement. All matched runs follow the same client sampling schedule.} A selected client uses batch size 64 for $\lceil 3n_k/(2\times64)\rceil$ paired human- and pseudo-instruction updates, where $n_k$ is its number of human training instructions. In the \emph{cross-group} run, \revChanged{the server aggregates the shared interface across both widths. Each client retains its native navigator and private projection $P_k$ in both the cross-group run and the within-group controls.} The \emph{within-group controls} \revChanged{replay the same rounds, aggregating interface updates only from selected clients of the evaluated size.} Approximately 8 wide-model and 4 compact-model clients participate per round: their controls contain 7,993/3,899 client visits and 44,146/25,864 paired updates, respectively. Together these recover all 12 sampled clients and 70,010 paired updates of the matched cross-group run. Controls use fixed terminal checkpoints. \revChanged{The full-population mixed and homogeneous runs use the same CLIP features and frozen Speaker, with augmentation routes sampled locally. For each run, we select the checkpoint with the highest validation SPL among 15 scheduled checkpoints. We break ties by higher SR and then by the earlier update.}

\revAdded{We measured communication and computation costs at each training stage by running the selected clients sequentially on a single RTX 5090. Speaker training accounted for approximately 81\% of the projected communication. Appendix~\ifdefined\includesupplement\ref{app:costs}\else A.8\fi{} reports measured transfer sizes, update times, and peak memory alongside projected per-client totals.}

\subsection{\revChanged{Results in Seen Environments}}

Table~\ref{tab:r2r_validation} reports the mixed FedHVLN federation, the homogeneous wide-model and compact-model FedHVLN federations, and their FedVLN baselines.

\begin{center}
  \begin{minipage}{0.96\linewidth}
  \small
  \refstepcounter{table}\label{tab:r2r_validation}
  \noindent\textbf{Table~\thetable:} R2R validation results over all 1,021 instructions. Mixed combines wide-model and compact-model clients; each homogeneous row uses one model size. All metrics are percentages; higher is better.\par\smallskip
  \centering
  \setlength{\tabcolsep}{4pt}
  \begin{tabular}{llrrrrr}
    \hline
    Config. & Method & OSR $\uparrow$ & SPL $\uparrow$ & SR $\uparrow$ & CLS $\uparrow$ & nDTW $\uparrow$ \\
    \hline
    Mixed & FedHVLN & 71.205 & 61.690 & 64.447 & 72.288 & 62.318 \\
    \hline
    Wide & FedHVLN & 74.437 & 63.019 & 66.895 & 71.816 & 61.378 \\
    Wide & FedVLN & 71.988 & 61.527 & 65.524 & 69.235 & 59.021 \\[2pt]
    Compact & FedHVLN & 72.478 & 62.331 & 65.328 & 72.576 & 62.594 \\
    Compact & FedVLN & 70.029 & 59.590 & 63.173 & 69.704 & 58.943 \\
    \hline
  \end{tabular}
  \end{minipage}
\end{center}

Table~\ref{tab:r2r_subgroup_controls} \revChanged{compares the final checkpoints} on identical validation subsets. Evaluated clients retain their instructions, initialization, sampling history, and paired-update budget; only the cross-group run receives interface updates from the other model size.

\begin{center}
  \begin{minipage}{0.96\linewidth}
  \small
  \refstepcounter{table}\label{tab:r2r_subgroup_controls}
  \noindent\textbf{Table~\thetable:} \revChanged{R2R validation with matched training rounds.} Cross-group uses 41 wide-model and 20 compact-model clients; each within-group control uses only the evaluated size. Differences are cross-group minus within-group in percentage points. \revAdded{For compact SR and SPL, the 95\% paired scene-bootstrap intervals span $[-2.52,8.99]$ and $[-2.29,8.53]$ points. Across 20,000 resamples, 86.4\% of SR and 88.0\% of SPL differences were positive.}\par\smallskip
  \centering
  \setlength{\tabcolsep}{4pt}
  \begin{tabular}{llrrrrr}
    \hline
    Training scope & Evaluated subset & OSR $\uparrow$ & SPL $\uparrow$ & SR $\uparrow$ & CLS $\uparrow$ & nDTW $\uparrow$ \\
    \hline
    Cross-group (61) & Wide (652) & 72.699 & 62.218 & 65.184 & 73.554 & 63.730 \\
    Within-group (41) & Wide (652) & 70.552 & 58.974 & 62.117 & 72.113 & 61.382 \\
    \multicolumn{2}{l}{\quad Difference (pp)} & +2.147 & +3.244 & +3.067 & +1.441 & +2.349 \\[2pt]
    Cross-group (61) & Compact (369) & 68.564 & 60.758 & 63.144 & 70.052 & 59.823 \\
    Within-group (20) & Compact (369) & 65.854 & 57.567 & 59.892 & 69.229 & 58.961 \\
    \multicolumn{2}{l}{\quad Difference (pp)} & +2.710 & +3.191 & +3.252 & +0.823 & +0.862 \\
    \multicolumn{2}{l}{\revAdded{Pooled difference (1,021)}} & \revAdded{+2.351} & \revAdded{+3.225} & \revAdded{+3.134} & \revAdded{+1.218} & \revAdded{+1.811} \\
    \hline
  \end{tabular}
  \end{minipage}
\end{center}

\begin{figure}[H]
  \centering
  \includegraphics[width=\linewidth]{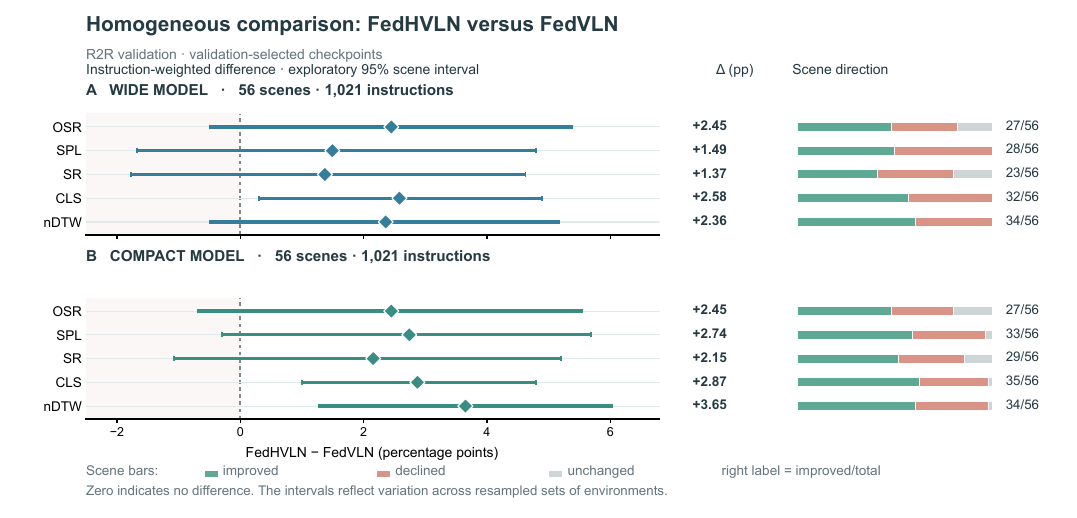}
  \caption{\textbf{Homogeneous FedHVLN versus FedVLN on the Table~\ref{tab:r2r_validation} validation set.} Panels A and B show the wide and compact models. Diamonds and whiskers are the instruction-weighted full-set difference and existing exploratory 95\% interval from 20,000 paired resamples of 56 validation environments. Scene bars count environments with positive, negative, and tied differences; the printed fraction gives the positive count. \revChanged{Each run is evaluated at its validation-selected checkpoint.} The mixed row has no matched FedVLN comparator.}
  \label{fig:table1_differences}
  \par\smallskip
  \begin{minipage}{\linewidth}
    \revMoved{The wide-model CLS interval and the compact-model CLS and nDTW intervals lie above zero; the other seven include zero. Supplementary Figure~S2 shows the scene-level SPL and SR changes.}
  \end{minipage}
\end{figure}

\paragraph{Homogeneous method comparison.} FedHVLN exceeds FedVLN on all five metrics with both model sizes (Table~\ref{tab:r2r_validation}). Wide and compact SR/SPL gains are 1.37/1.49 and 2.15/2.74 points, respectively; OSR, CLS, and nDTW also improve, indicating better endpoint success and reference-route agreement. Figure~\ref{fig:table1_differences} shows these ten point differences with paired-scene intervals.

\begin{figure}[H]
  \centering
  \includegraphics[width=\linewidth]{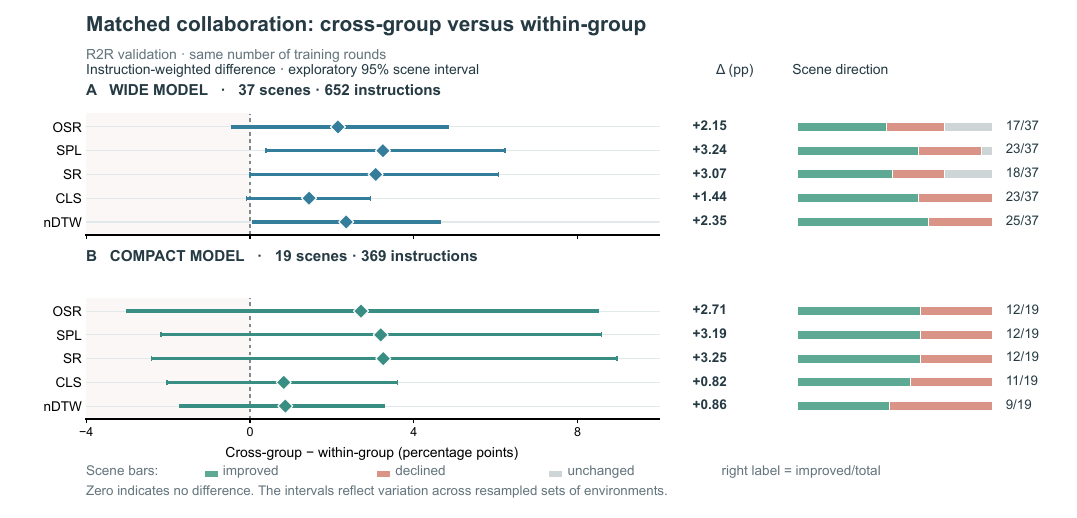}
  \caption{\textbf{Matched cross-group versus within-group comparison in Table~\ref{tab:r2r_subgroup_controls}.} Panels A and B show the wide (37 environments) and compact (19 environments) validation subsets. Diamonds and whiskers are full-subset instruction-weighted differences and existing exploratory 95\% intervals from 20,000 paired environment resamples within each subset. Scene bars show positive, negative, and tied environment differences, with the positive count printed. \revChanged{We compare the fixed final checkpoints.}}
  \label{fig:table2_uncertainty}
\end{figure}

\paragraph{\revChanged{Cross-width collaboration.}} \revChanged{With each client's data, initialization, and update budget held fixed, sharing the language interface across widths improved all five metrics for both groups. Wide navigators gained 3.07 points in SR and 3.24 in SPL, and compact navigators gained 3.25 and 3.19 points, respectively. The native navigator and its projection remained private in both conditions. The wide-model SPL and nDTW intervals lie above zero. All five compact-model intervals cross zero.} \revAdded{For SR and SPL, most paired resamples still favor cross-width sharing (Table~\ref{tab:r2r_subgroup_controls}).} \revChanged{Appendices~A.4 and A.5 give the scene-level changes and route examples. Appendix~\ifdefined\includesupplement\ref{app:loss}\else A.9\fi{} gives the training loss curves.}

\paragraph{\revMoved{Heterogeneous versus homogeneous performance.}} \revMoved{On the same 1,021-instruction validation set, homogeneous wide-model FedHVLN exceeds the mixed federation by 2.45 percentage points in SR and 1.33 in SPL; homogeneous compact-model FedHVLN exceeds it by 0.88 and 0.64 points, respectively. The mixed run therefore does not show an accuracy advantage over either homogeneous run. Because the federation's model composition also changes, these differences do not isolate the effect of cross-structure aggregation.}

\begingroup\revAddColor
\subsection{Generalization to Unseen Environments}
\label{sec:unseen-results}
Across all 2,349 human instructions in the 11 R2R \texttt{val\_unseen} environments, mixed FedHVLN achieved higher SR and SPL than both FedVLN baselines. Its SR/SPL advantage over the stronger baseline was 1.28/0.81 percentage points on arrival and 0.60/0.65 points after pre-exploration. The compact-to-wide navigator ratio matched the seen setting. Each client initialized its private parameters from its corresponding seen-trained local navigator. During 30 rounds of pre-exploration, clients used local routes with Speaker-generated instructions. We reserved the human instructions for evaluation and averaged each method's own checkpoint weights from rounds 20, 25, and 30 for its final evaluation.

\begin{center}
\begin{minipage}{0.96\linewidth}
\small
\refstepcounter{table}\label{tab:unseen-main}
\noindent\textbf{Table~\thetable:} Navigation before and after pre-exploration in unseen environments. SR and SPL are percentages. \ifdefined\includesupplement Table~\ref{tab:unseen-five} in Appendix~\ref{app:unseen-protocol}\else Table~4 in Appendix~A.6\fi{} reports all five metrics with 95\% bootstrap intervals for each method.\par\smallskip
\centering
\begin{tabular}{lrrrr}
\hline
& \multicolumn{2}{c}{Before pre-exploration} & \multicolumn{2}{c}{After pre-exploration}\\
Method & SR & SPL & SR & SPL\\
\hline
Mixed FedHVLN & \textbf{53.77} & \textbf{49.52} & \textbf{67.18} & \textbf{64.47}\\
Compact FedVLN & 52.49 & 48.71 & 66.20 & 63.27\\
Wide FedVLN & 51.13 & 46.50 & 66.58 & 63.82\\
\hline
\end{tabular}
\end{minipage}
\end{center}

\subsection{Additional Routes and the Two Instruction Encoders}
\label{sec:route-encoder-comparisons}
\paragraph{Learning from additional routes.} At the same update budget, training on new routes with Speaker descriptions improved pooled SR by 6.86 points and SPL by 7.20 points over replaying existing human instruction--route pairs. The comparison covers all 1,021 \texttt{val\_seen} instructions and measures the joint contribution of the additional routes and their generated descriptions.

\paragraph{Adapting to generated instructions.} On seen environments, encoding pseudo-instructions directly with $E$ scored slightly higher than using a separate $G$ (0.490 SR and 0.415 SPL points). In unseen pre-exploration, both variants started from the same checkpoint and used the same weight-anchoring rule. Updating $G$ on the generated instructions with $E$ frozen yielded 67.18\% SR and 64.47\% SPL. Updating $E$ directly on those instructions yielded 62.54\% and 60.39\%. The separate encoder helped when clients adapted to a new environment using only generated instructions and subsequently followed human instructions.

\paragraph{Using the shared features after adaptation.} We kept the adapted model fixed and changed only its instruction path at inference. On the same 2,349 human instructions, the deployed $E\!\rightarrow\!D$ path achieved 67.18\% SR. Disabling the auxiliary language input yielded 62.88\% SR. The 4.30-point difference measures the contribution of the shared instruction features to the adapted policy. Appendix~\ifdefined\includesupplement\ref{app:route-encoders}\else A.7\fi{} details the matched comparisons and the anchoring rule.
\par\endgroup

\filbreak

\section{Limitations}
\label{sec:limitations}

\revChanged{We evaluated model-width heterogeneity with two Seq2Seq listeners that use the same CLIP features. For module-level differences, such as a dense block and a mixture-of-experts block, the aggregation rule can still apply if each navigator can consume the projected instruction features. Testing such modules and different visual backbones is a direction for future work. Navigator-architecture differences, such as a recurrent policy and a Transformer policy, can change where and how instructions guide action selection and may require a different interface.} \revChanged{Our cost measurements cover individual updates on one GPU. Cumulative communication and local update time are projections based on client participation and update counts.}

\section{Conclusion}
\label{sec:conclusion}

FedHVLN enables structurally different VLN models to participate in one federation without averaging incompatible native parameters. Its four training stages aggregate compatible language-side modules while each client's native navigator remains local. The human-instruction encoder and shared transformation are reused at inference after pseudo-instruction training. On the 1,021-instruction R2R validation set, the mixed federation reaches 64.45\% SR and 61.69\% SPL.

\revChanged{Cross-group aggregation yields pooled gains} of \revChanged{3.134 SR and 3.225 SPL} points over the within-group controls while preserving each evaluated subset's local data and update budget. Point differences favor cross-group aggregation on all five metrics for both model sizes. \revChanged{FedHVLN also improved all five metrics over FedVLN in the homogeneous comparisons.} \revAdded{The mixed-width federation retained its SR and SPL advantage over both FedVLN baselines on human instructions in unseen environments, both on arrival and after pre-exploration.}

\clearpage
\subsection*{Reproducibility statement}
Section~\ref{sec:method} specifies the four training stages, the client-side updates, the shared-module aggregation rule, and the inference path.
\revChanged{Section~\ref{sec:experiments} describes the R2R data split, model widths, client sampling schedule, local update budgets, checkpoint selection, evaluation metrics, and matched comparisons.} \revChanged{The appendix gives the assumptions and proofs for the shared-interface analysis, the unseen evaluation and resampling protocols, the route and encoder comparisons, and the stage-by-stage cost measurements.}

\subsection*{AI use statement}
\revChanged{We used generative AI tools to polish the manuscript and to organize and draft parts of the revision from author-provided experiment records, summarize numerical comparisons, format tables, and check the layout. The authors take responsibility for the manuscript and its claims.}

\ificlrfinal
\subsubsection*{Acknowledgments}
This project is supported by the Ministry of Education, Singapore, under its Academic Research Fund Tier 1 (NTU Tier 1, RG104/25) and the NTU Start Up Grant awarded to Yong Wang. Any opinions, findings and conclusions or recommendations expressed in this material are those of the author(s) and do not reflect the views of the Ministry of Education, Singapore.
\fi

\bibliography{iclr2027_conference}
\bibliographystyle{iclr2027_conference}

\ifdefined\includesupplement
\clearpage
\appendix
\section{Supplementary Material}
\setcounter{figure}{0}
\renewcommand{\thefigure}{S\arabic{figure}}
\renewcommand{\theHfigure}{S\arabic{figure}}

\subsection{Illustrative navigation routes with scene views}

Figure~\ref{fig:routes} shows each route pair at its first divergent viewpoint. The two scene views in each case face the respective next viewpoints selected from the same location. Both models follow the same instruction from the R2R validation set. The homogeneous comparator is wide-model FedHVLN in panels (a)--(c) and compact-model FedHVLN in panel (d); the mixed FedHVLN client uses the corresponding native model size in each case. In (a,b), both reach the goal but the mixed model follows a shorter reference route; in (c,d), the mixed model reaches the goal while the homogeneous model stops outside the 3 m radius.

\begin{figure}[H]
  \centering
  \includegraphics[width=0.66\linewidth]{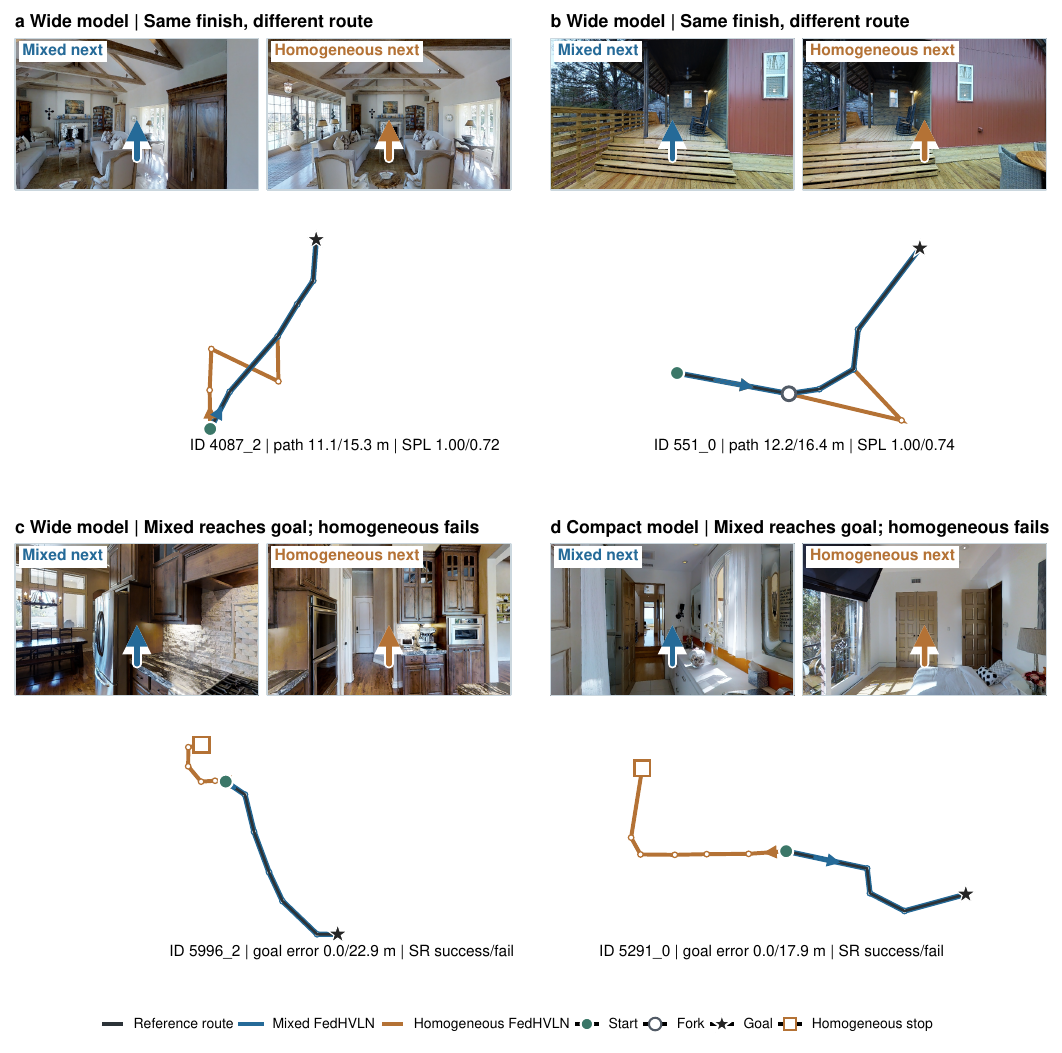}
  \caption{\textbf{R2R route decisions at the first fork.} Each paired scene view is projected from original Matterport3D skybox faces at the same divergence viewpoint and centered on one method's actual next graph viewpoint. Colored arrows mark those outgoing choices; the lower map shows the complete paths. A green dot marks the start, a gray ring the later fork in (b), a star the common goal, and an ochre square the homogeneous stop in (c,d). Black dotted reference routes overlie blue mixed paths; ochre dashed lines show homogeneous paths. In (a,b), both reach the exact goal; labels give path length/SPL (mixed/homogeneous). In (c,d), mixed succeeds and homogeneous fails under the 3 m endpoint rule; labels give endpoint errors. Images: Matterport3D~\citep{chang2017matterport3d}.}
  \label{fig:routes}
\end{figure}

These four examples from the R2R validation set illustrate the different route choices made by the mixed and homogeneous models for the same instructions.

\subsection{Conditions for beneficial cross-structure sharing}

Let $\theta_k\in\mathbb R^{p_{s(k)}}$ denote client $k$'s native parameters, where $s(k)\in\{1,2\}$ indexes its structural group and the native widths $p_1$ and $p_2$ need not match. Let $\psi\in\mathbb R^q$ denote one compatible language-side module selected for aggregation in a given training stage, such as $D$ in Stage~3. FedHVLN aggregates its updates in the common $\mathbb R^q$ space while leaving every $\theta_k$ local. Cross-structure aggregation therefore does not require identifying coordinates of incompatible native models.

We analyze a shared-interface update with the native and private parameters fixed, and identify when the two structural groups reinforce one another.

For the clients participating in one round, let $a_k>0$ be their normalized aggregation weights, with $\sum_k a_k=1$. Write $\pi_s=\sum_{k:s(k)=s}a_k$ and define the group objective for the interface by
\begin{equation}
  F_s(\psi)=\sum_{k:s(k)=s}\frac{a_k}{\pi_s}
  f_k(\theta_k,\psi),\qquad
  F(\psi)=\pi_1 F_1(\psi)+\pi_2 F_2(\psi).
  \label{eq:group_objective}
\end{equation}
Here $f_k$ is the expected local navigation loss for the stage and shared module under consideration, with $\theta_k$ fixed for this analysis. Set $g_s=\nabla F_s(\psi)$ and $g=\pi_1 g_1+\pi_2 g_2$. Consider the shared-module update $\psi^+=\psi-\alpha g$.

\begin{proposition}[Conditional benefit and interference of shared updates]
\label{prop:alignment}
Suppose each $F_s$ has an $L_s$-Lipschitz gradient. For $s\in\{1,2\}$ and the other group $\bar s$,
\begin{equation}
 F_s(\psi^+)\leq F_s(\psi)
 -\alpha\!\left[\pi_s\norm{g_s}^2+
 \pi_{\bar s}\langle g_s,g_{\bar s}\rangle\right]
 +\frac{L_s\alpha^2}{2}\norm{g}^2.
 \label{eq:group_descent}
\end{equation}
Thus group $s$ decreases when the first-order decrease in Eq.~\ref{eq:group_descent} exceeds its curvature term. For $L=\max(L_1,L_2)$ and $0<\alpha<2/L$, the joint objective satisfies
\begin{equation}
 F(\psi^+)\leq F(\psi)
 -\alpha\left(1-\frac{L\alpha}{2}\right)\norm{g}^2.
 \label{eq:joint_descent}
\end{equation}
\end{proposition}

\begin{proof}
The descent lemma applied to $F_s$ at $\psi$ with displacement $-\alpha g$ gives
$F_s(\psi^+)\leq F_s(\psi)-\alpha\langle g_s,g\rangle+(L_s\alpha^2/2)\norm{g}^2$.
Substituting $g=\pi_sg_s+\pi_{\bar s}g_{\bar s}$ yields Eq.~\ref{eq:group_descent}. Because a nonnegative weighted sum of the $F_s$ is $L$-smooth and $\nabla F(\psi)=g$, the same lemma applied to $F$ yields Eq.~\ref{eq:joint_descent}.
\end{proof}

The cross-group inner product $\langle g_1,g_2\rangle$ is the interaction term. We next give a sufficient condition for positive alignment and, consequently, a step-size range in which sharing decreases both group objectives.

\begin{proposition}[Common-task signal and simultaneous group descent]
\label{prop:common_signal}
Suppose $g_1=h+e_1$ and $g_2=h+e_2$ for a nonzero common-task component $h$, with $\norm{e_1},\norm{e_2}\leq\rho\norm{h}$ and $0\leq\rho<\sqrt{2}-1$. Then
\begin{equation}
 \langle g_1,g_2\rangle\geq(1-2\rho-\rho^2)\norm{h}^2>0.
 \label{eq:common_alignment}
\end{equation}
Writing $Q_s=\pi_s\norm{g_s}^2+\pi_{\bar s}\langle g_s,g_{\bar s}\rangle$, we have $Q_1,Q_2>0$. If $L_1,L_2>0$ and
\begin{equation}
 0<\alpha<\min_{s\in\{1,2\}}\frac{2Q_s}{L_s\norm{g}^2},
 \label{eq:both_group_stepsize}
\end{equation}
then $F_1(\psi^+)<F_1(\psi)$ and $F_2(\psi^+)<F_2(\psi)$.
\end{proposition}

\begin{proof}
Expanding $\langle h+e_1,h+e_2\rangle$ and applying Cauchy--Schwarz yields Eq.~\ref{eq:common_alignment}. Positive alignment makes each $Q_s$ strictly positive, since $\pi_s>0$ and $g_s\neq 0$. Equation~\ref{eq:group_descent} then gives strict descent for both groups under Eq.~\ref{eq:both_group_stepsize}.
\end{proof}

In FedHVLN, both structural groups solve instruction-following navigation with a compatible shared language-side module. This provides a possible common source for $h$, while their local native models may yield structure-specific deviations $e_1$ and $e_2$. Equation~\ref{eq:common_alignment} makes the useful-sharing regime explicit: when the common task signal dominates those deviations, cross-structure aggregation supplies a descent direction for both groups at a sufficiently small step size.

\subsection{Scene-level homogeneous method differences}

Figure~\ref{fig:table1_scene_delta} shows every validation environment behind the homogeneous SPL and SR comparisons in Table~1 of the main paper. SPL is higher for FedHVLN in 28 of 56 environments with the wide model and 33 of 56 with the compact model; SR is higher in 23 and 29 environments, respectively. The positive full-set differences therefore coexist with negative and zero scene-level differences.

\begin{figure}[H]
  \centering
  \includegraphics[width=0.9\linewidth]{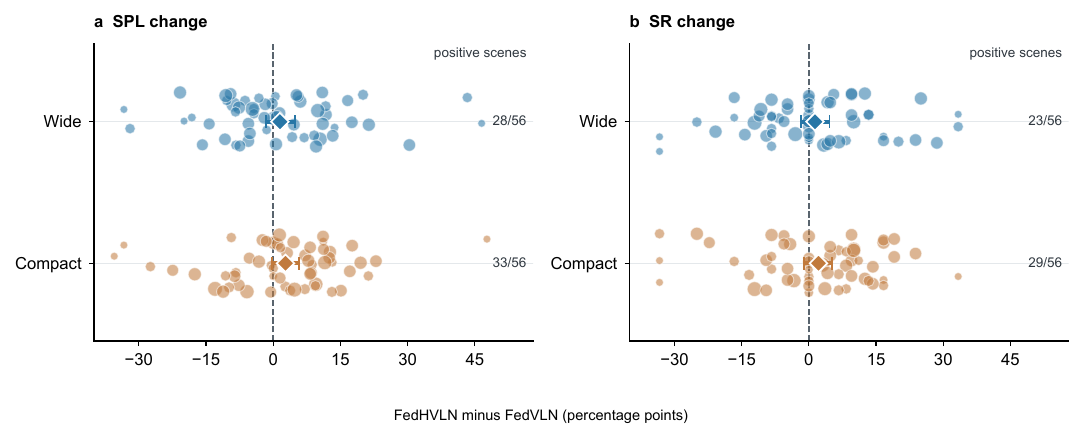}
  \caption{\textbf{Scene-level SPL and SR changes for homogeneous FedHVLN versus FedVLN.} Panels a and b show FedHVLN-minus-FedVLN differences on the same 56 validation environments (1,021 instructions) for each model size. Each circle is one environment, with area proportional to its instruction count. Diamonds are full-set instruction-weighted differences from Table~1 of the main paper; whiskers are exploratory 95\% percentile intervals from 20,000 paired scene resamples. Fractions count positive environments, with ties retained in the denominator. \revChanged{Each method is evaluated at its own validation-selected checkpoint.}}
  \label{fig:table1_scene_delta}
\end{figure}

\subsection{Scene-level matched-control differences}

Figure~\ref{fig:scene_delta} shows the SPL and SR changes from Table~2 of the main paper by validation environment. SPL improves in 23 of 37 wide-model and 12 of 19 compact-model environments; two wide-model environments have equal SPL under both training scopes. Negative scene changes remain. The wide-model SPL interval lies above zero, whereas its SR interval reaches zero and both compact-model intervals cross zero, indicating less consistent gains across compact-model scene compositions.

\revAdded{For the compact group (19 environments, 369 instructions), the paired differences in SR were positive in 86.4\% of the 20,000 scene resamples, negative in 11.8\%, and zero in 1.8\%. For SPL, 88.0\% were positive and 12.0\% negative. These fractions count resampled sets of environments for the fixed pair of trained models.}

\begin{figure}[H]
  \centering
  \includegraphics[width=0.9\linewidth]{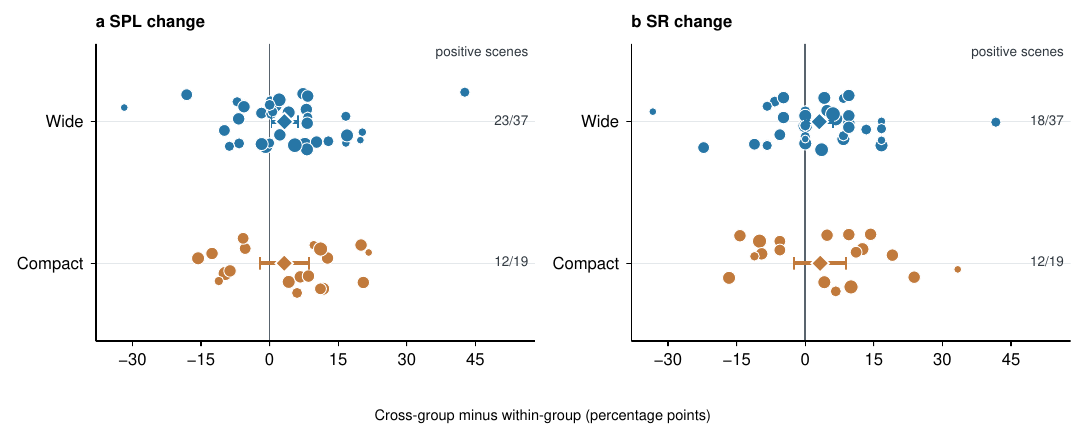}
  \caption{\textbf{Scene-level SPL and SR changes under cross-group interface aggregation.} Panels a and b show cross-group minus matched within-group controls \revChanged{after the same number of training rounds.} Circles show all 37 wide-model validation environments (652 instructions) and 19 compact-model environments (369 instructions), with area proportional to instruction count. Diamonds are full-subset instruction-weighted differences in Table~2 of the main paper; whiskers are exploratory 95\% percentile intervals from 20,000 paired environment resamples within each model size. \revChanged{The fractions show the proportion of environments with a positive difference. Environments with zero difference remain in the denominator.}}
  \label{fig:scene_delta}
\end{figure}

\clearpage
\subsection{Navigation examples in seen and unseen environments}
\label{sec:pavg-navigation-examples}

For Figures~\ref{fig:pavg-seen}--\ref{fig:pavg-unseen-after}, we selected 18 instructions from the 60k PAvg comparison on which Mixed FedHVLN stopped within 3\,m of the goal and both FedVLN baselines failed. \revChanged{These selected cases illustrate individual decisions. The compact branch shown in the unseen examples identifies the navigator used for those particular instructions. The full-split evaluation in Appendix~A.6 uses the same compact-to-wide mix as the seen setting.}

\begin{figure}[H]
  \centering
  \includegraphics[width=\linewidth]{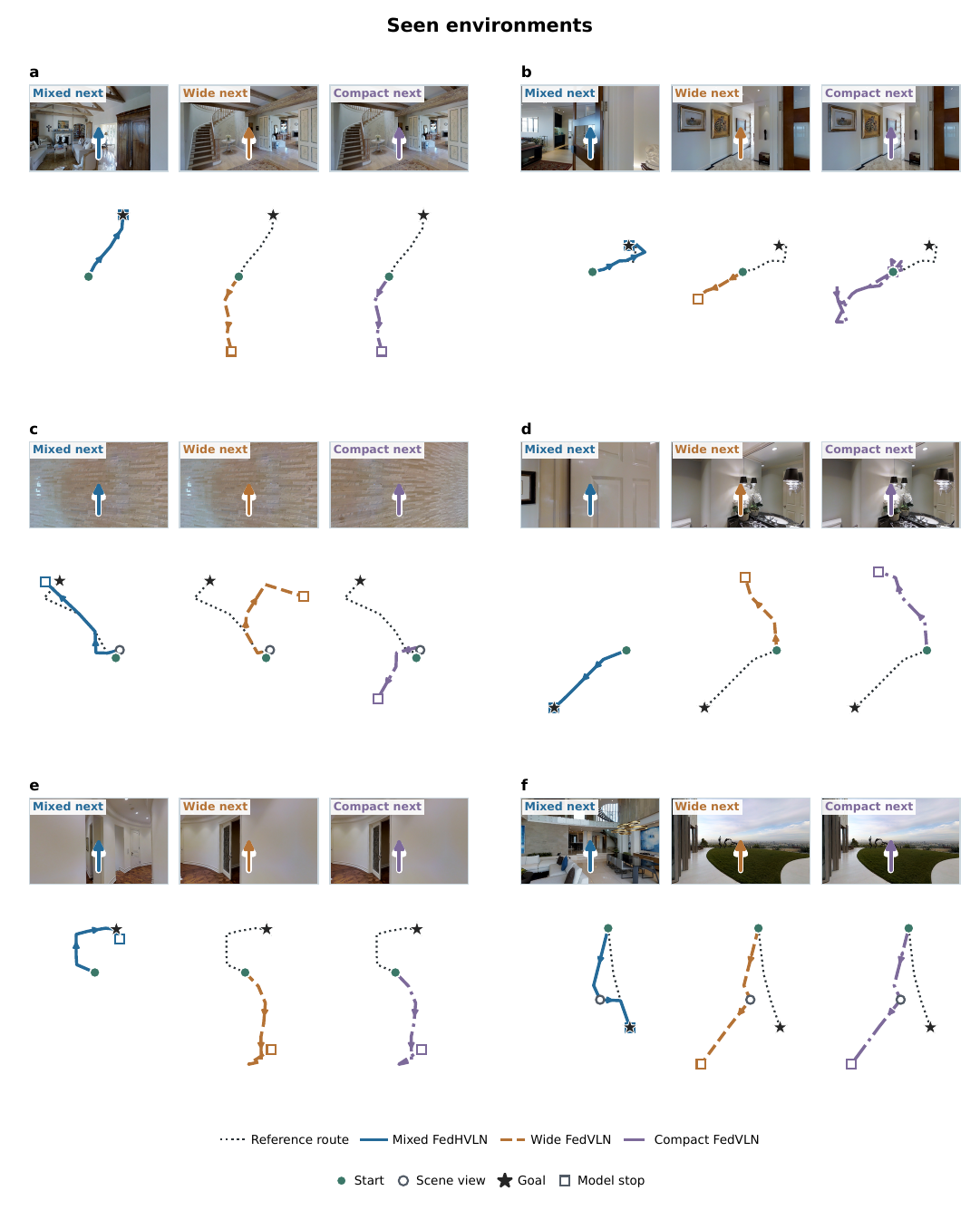}
  \caption{\textbf{Navigation in seen environments.} From left to right, Mixed FedHVLN (blue), Wide FedVLN (orange-brown), and Compact FedVLN (purple) share the instruction, start, and goal. Mixed FedHVLN uses the native scene width (wide in (a)--(c), compact in (d)--(f)). Each scene view projects the original Matterport3D panorama~\citep{chang2017matterport3d} at a common decision viewpoint. The arrow marks the model's next move, and the map below shows its complete route.}
  \label{fig:pavg-seen}
\end{figure}

\clearpage
\begin{figure}[H]
  \centering
  \includegraphics[width=\linewidth]{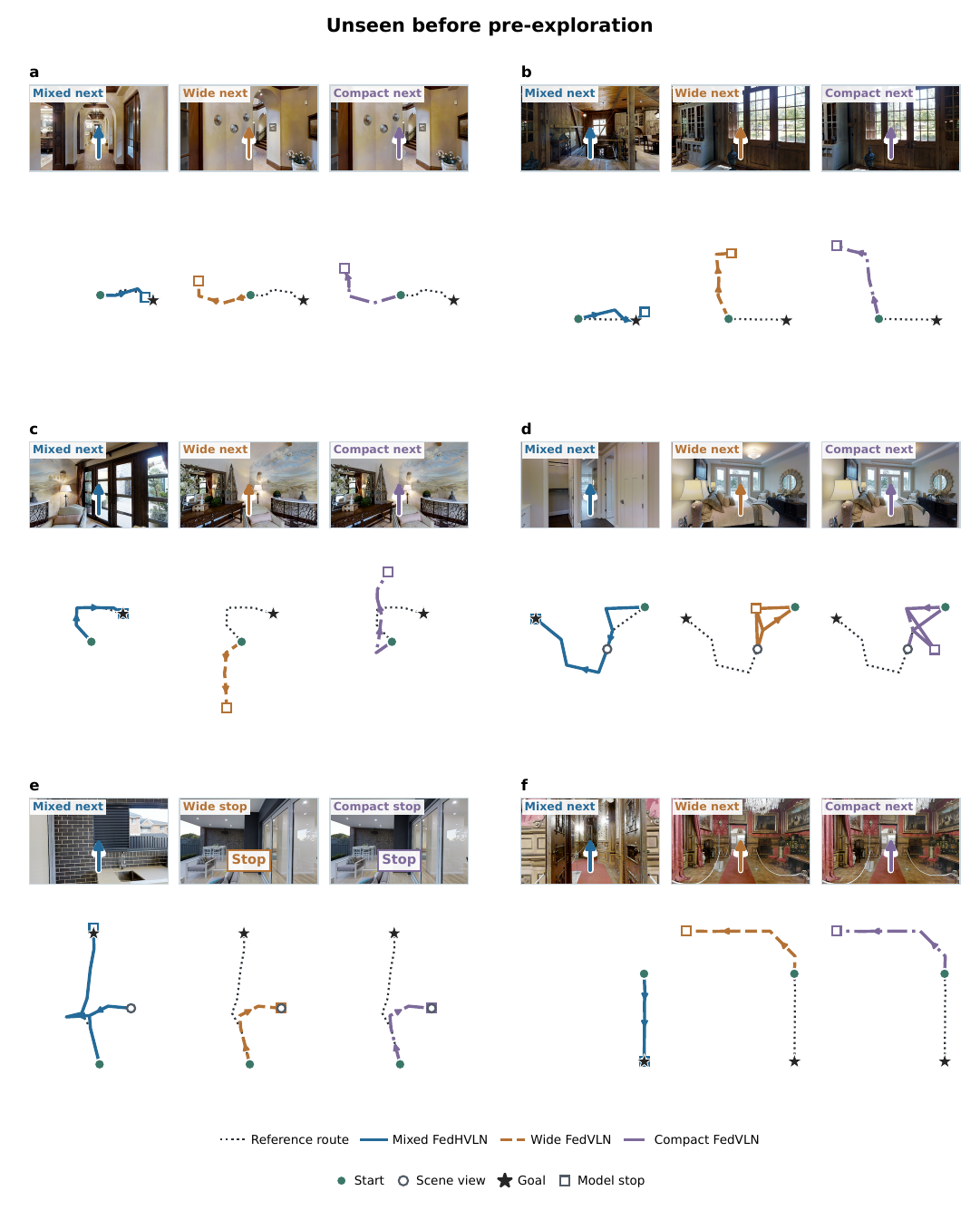}
  \caption{\textbf{Navigation in unseen environments before pre-exploration.} The mixed model uses its compact branch in all six cases. In (e), both FedVLN baselines choose \textit{Stop} at the pictured viewpoint, while Mixed FedHVLN continues. Across all three figures, the dark gray dotted line traces the reference route, the green dot marks the start, and the black star marks the goal. An open square marks each model's endpoint. A gray ring marks the pictured viewpoint when it differs from both the start and the goal.}
  \label{fig:pavg-unseen-before}
\end{figure}

\clearpage
\begin{figure}[H]
  \centering
  \includegraphics[width=\linewidth]{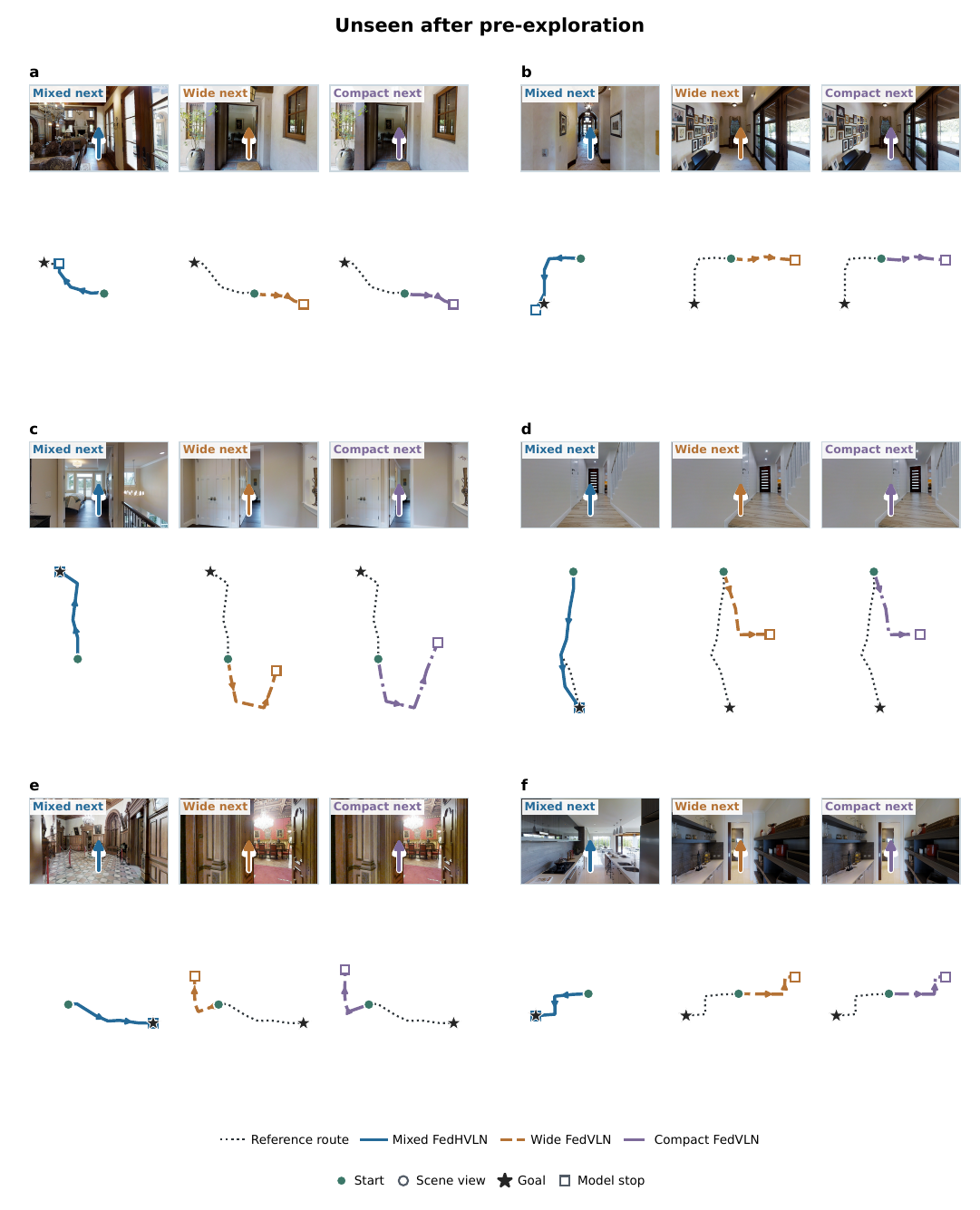}
  \caption{\textbf{Navigation in unseen environments after pre-exploration.} The left column shows the locally adapted compact branch of Mixed FedHVLN. The middle and right columns show Wide FedVLN and Compact FedVLN, respectively. Each triplet compares the models on one instruction. The instructions differ from those in Figure~\ref{fig:pavg-unseen-before}, so corresponding panels cannot establish how pre-exploration changed an individual route.}
  \label{fig:pavg-unseen-after}
\end{figure}

\clearpage
\begingroup\revAddColor
\subsection{Unseen evaluation before and after pre-exploration}
\label{app:unseen-protocol}

We evaluated the same 2,349 human instructions in the 11 R2R \texttt{val\_unseen} environments before and after pre-exploration. In the mixed federation, the ratio of compact to wide navigators matched the seen setting. Each client initialized its private parameters from its corresponding seen-trained local model. At round 0, the navigator received human instructions immediately on entry. During pre-exploration, all 11 clients participated in each of 30 rounds and trained on their local routes using only Speaker-generated instructions. We reserved the human instructions for evaluation. For the post-exploration evaluation, each method averaged its own checkpoint weights from rounds 20, 25, and 30 and decoded once per instruction.

Each method began pre-exploration from its own checkpoint after the same amount of training. Across all clients, pre-exploration comprised 9,180 local updates. We used RMSprop with an initial learning rate of $10^{-4}$ and cosine decay over rounds. We report instruction-level means. We drew 2,000 bootstrap samples of 2,349 instructions with replacement and used the 2.5th and 97.5th percentiles to form each interval.

\begin{center}
\begin{minipage}{0.98\linewidth}
\small
\refstepcounter{table}\label{tab:unseen-five}
\noindent\textbf{Table~\thetable.} Navigation in unseen environments. Entries are percentages with 95\% instruction-bootstrap intervals.\par\smallskip
\centering
\setlength{\tabcolsep}{3pt}
\begin{tabular}{lrrr}
\hline
Metric & Mixed FedHVLN & Compact FedVLN & Wide FedVLN \\
\hline
\multicolumn{4}{l}{\emph{Before pre-exploration}} \\
SR & 53.77 [51.85, 55.81] & 52.49 [50.49, 54.58] & 51.13 [49.17, 53.21] \\
SPL & 49.52 [47.60, 51.38] & 48.71 [46.85, 50.66] & 46.50 [44.67, 48.44] \\
OSR & 60.58 [58.66, 62.62] & 58.58 [56.53, 60.62] & 58.19 [56.24, 60.20] \\
CLS & 60.55 [59.30, 61.86] & 60.60 [59.36, 61.85] & 58.15 [56.84, 59.50] \\
nDTW & 48.48 [46.97, 50.05] & 48.33 [46.91, 49.87] & 45.37 [43.90, 46.92] \\
\hline
\multicolumn{4}{l}{\emph{After pre-exploration}} \\
SR & 67.18 [65.26, 69.09] & 66.20 [64.37, 68.11] & 66.58 [64.62, 68.58] \\
SPL & 64.47 [62.61, 66.33] & 63.27 [61.52, 65.12] & 63.82 [61.93, 65.75] \\
OSR & 73.90 [72.12, 75.73] & 73.61 [71.94, 75.39] & 75.31 [73.52, 77.06] \\
CLS & 72.66 [71.51, 73.87] & 72.37 [71.27, 73.47] & 72.84 [71.74, 74.04] \\
nDTW & 66.52 [65.14, 68.06] & 66.26 [64.83, 67.67] & 66.31 [64.88, 67.89] \\
\hline
\end{tabular}
\end{minipage}
\end{center}

\begin{center}
\begin{minipage}{0.98\linewidth}
\small
\refstepcounter{table}\label{tab:unseen-rounds}
\noindent\textbf{Table~\thetable.} SR (\%) at individual pre-exploration checkpoints. The last column evaluates the model obtained by averaging weights from rounds 20, 25, and 30.\par\smallskip
\centering
\setlength{\tabcolsep}{3pt}
\begin{tabular}{l*{8}{r}}
\hline
Method & 0 & 5 & 10 & 15 & 20 & 25 & 30 & Averaged \\
\hline
Mixed FedHVLN & 53.77 & 65.09 & 65.56 & 66.24 & 66.71 & 67.14 & 67.01 & 67.18 \\
Compact FedVLN & 52.49 & 64.71 & 64.92 & 65.48 & 65.94 & 66.16 & 66.28 & 66.20 \\
Wide FedVLN & 51.13 & 65.39 & 65.56 & 65.99 & 66.37 & 66.84 & 67.31 & 66.58 \\
\hline
\end{tabular}
\end{minipage}
\end{center}

Figures~\ref{fig:unseen-sr-curve} and~\ref{fig:unseen-round-differences} show how the comparisons evolved during pre-exploration. Mixed FedHVLN achieved higher SR and SPL than compact FedVLN at all seven checkpoints. Against wide FedVLN, its nDTW was higher at all seven, while its SR was higher at four, tied at one, and lower at two.

\begin{figure}[H]
  \centering
  \includegraphics[width=\linewidth]{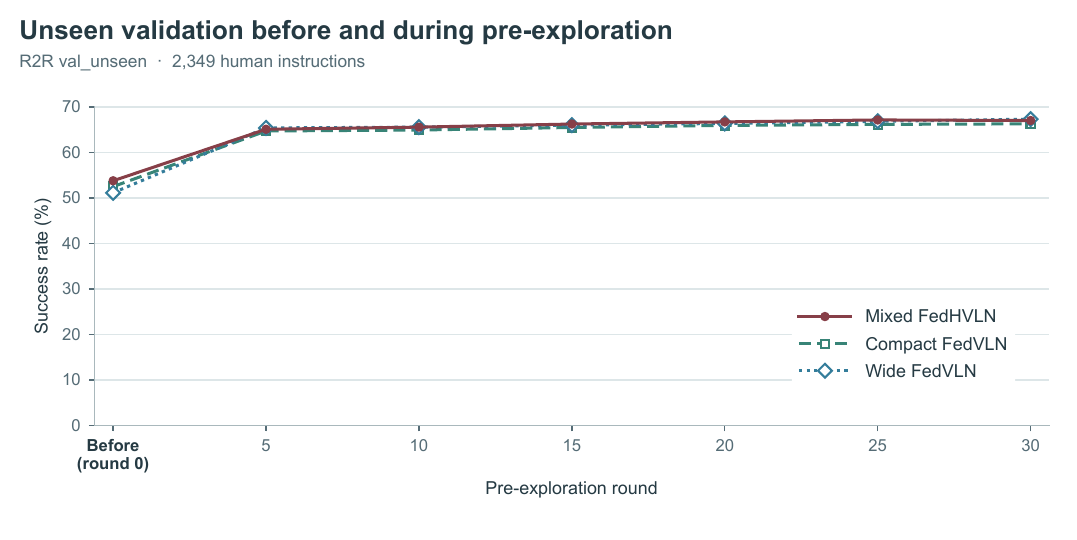}
  \caption{\revAdded{\textbf{Success rate before and during unseen pre-exploration.} At round 0, the navigators follow human instructions on arrival in the unseen environments. Each subsequent point evaluates an individual checkpoint on the same 2,349 instructions. The last point uses the round-30 checkpoint. Table~\ref{tab:unseen-rounds} also reports the separate evaluation after checkpoint weight averaging.}}
  \label{fig:unseen-sr-curve}
\end{figure}

\begin{figure}[H]
  \centering
  \includegraphics[width=\linewidth]{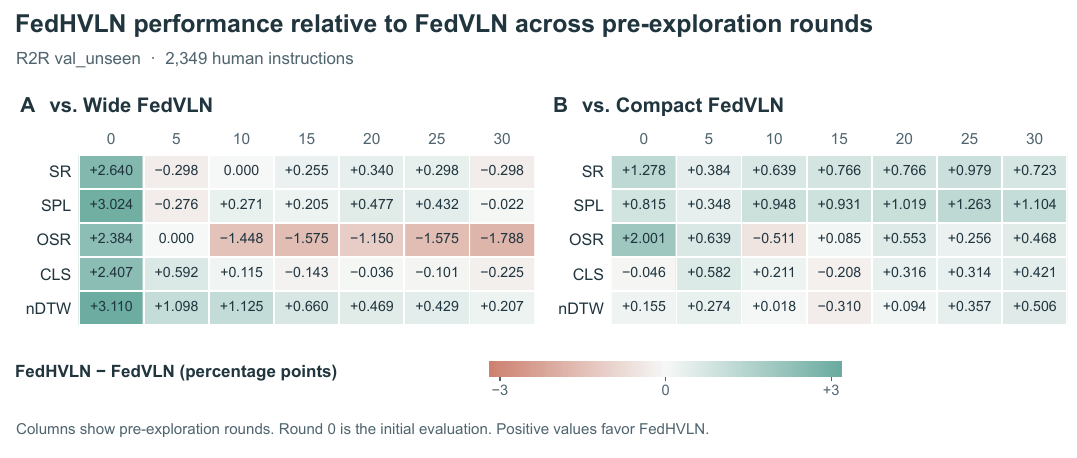}
  \caption{\revAdded{\textbf{Differences from FedVLN at each unseen evaluation checkpoint.} Each cell gives the mixed FedHVLN score minus the wide FedVLN score (A) or the compact FedVLN score (B), in percentage points. Both panels use the same color scale centered on zero.}}
  \label{fig:unseen-round-differences}
\end{figure}

\subsection{Route supervision and language-path controls}
\label{app:route-encoders}

\paragraph{Seen training.} We compared the full model with two training variants. In one, the same new routes and Speaker-generated instructions trained the navigator with $E$ as the pseudo-instruction encoder. In the other, clients replayed existing human instruction--route pairs in place of the new routes and generated instructions. Each variant followed the same client schedule and training budget. We evaluated the fixed final checkpoints on all 1,021 held-out instructions from 56 seen environments, including 652 wide-client instructions and 369 compact-client instructions.

\begin{center}
\begin{minipage}{0.98\linewidth}
\small
\refstepcounter{table}\label{tab:route-controls}
\noindent\textbf{Table~\thetable.} Seen validation at a matched update budget. Scores are percentages. Differences in the last two rows are computed before rounding and expressed in percentage points.\par\smallskip
\centering
\setlength{\tabcolsep}{3pt}
\begin{tabular}{lrrrrrr}
\hline
 & \multicolumn{2}{c}{Wide (652)} & \multicolumn{2}{c}{Compact (369)} & \multicolumn{2}{c}{Pooled (1,021)} \\
Training variant & SR & SPL & SR & SPL & SR & SPL \\
\hline
New routes, separate $G$ & 65.184 & 62.218 & 63.144 & 60.758 & 64.447 & 61.690 \\
New routes, direct $E$ & 64.417 & 61.552 & 65.854 & 63.083 & 64.936 & 62.105 \\
Human-route replay & 56.595 & 53.380 & 59.350 & 56.453 & 57.591 & 54.491 \\
\hline
Separate $G$ minus replay & \(+8.589\) & \(+8.838\) & \(+3.794\) & \(+4.305\) & \(+6.856\) & \(+7.200\) \\
Direct $E$ minus separate $G$ & \(-0.767\) & \(-0.666\) & \(+2.710\) & \(+2.325\) & \(+0.490\) & \(+0.415\) \\
\hline
\end{tabular}
\end{minipage}
\end{center}

\paragraph{Encoding pseudo-instructions in unseen environments.} Both variants began pre-exploration from the same checkpoint and used the same generated descriptions. The dedicated-$G$ variant updated $G$ while freezing the human-instruction encoder $E$. The direct-$E$ variant used and updated $E$ on those descriptions. Both applied the same anchoring rule to the language modules $M\in\{G,E,D\}$. Let $M_0$ denote a module's own pre-exploration weights and $\widetilde M_r$ its weights immediately after aggregation in round $r$. We set
\[
  M_r=\rho\,\widetilde M_r+(1-\rho)\,M_0,\qquad \rho=0.9.
\]
Each round thus retained a 10\% contribution from the starting weights of that module. Both variants used the human-instruction path for evaluation. For their paired differences, we used the same resampled instruction IDs for both variants in each of the 2,000 bootstrap samples.

\begin{center}
\begin{minipage}{0.98\linewidth}
\small
\refstepcounter{table}\label{tab:unseen-encoders}
\noindent\textbf{Table~\thetable.} Human-instruction navigation after unseen pre-exploration. The first comparison changes which encoder is adapted and reports paired 95\% instruction-bootstrap intervals. The second changes only the inference path of the fixed separate-$G$ model. Scores are percentages and differences are percentage points.\par\smallskip
\centering
\setlength{\tabcolsep}{3pt}
\begin{tabular}{lrrr}
\hline
Metric & Separate $G$, frozen $E$ & Direct $E$ update & Separate $G$ minus direct $E$ \\
\hline
SR & 67.18 & 62.54 & \(+4.64\;[+2.94,+6.51]\) \\
SPL & 64.47 & 60.39 & \(+4.08\;[+2.44,+5.85]\) \\
OSR & 73.90 & 69.09 & \(+4.81\;[+3.28,+6.39]\) \\
CLS & 72.66 & 70.65 & \(+2.01\;[+1.08,+2.93]\) \\
nDTW & 66.52 & 64.90 & \(+1.62\;[+0.47,+2.76]\) \\
\hline
Metric & $E\!\rightarrow\!D$ enabled & Auxiliary input off & Enabled minus off \\
\hline
SR & 67.18 & 62.88 & \(+4.30\) \\
\hline
\end{tabular}
\end{minipage}
\end{center}

\paragraph{Human-instruction inference after adaptation.} We fixed the post-exploration model trained with the separate $G$ and changed only the auxiliary language input at inference. On the same 2,349 human instructions, SR was 67.18\% through $E\!\rightarrow D$ and 62.88\% with the auxiliary language input disabled. The shared instruction features therefore contributed 4.30 percentage points of SR for this adapted navigator.

\subsection{Communication and computation during training}
\label{app:costs}

For these measurements, we ran the selected clients sequentially on a single RTX 5090. We matched each FedHVLN client to a FedVLN client of the same width in the same R2R scene. At batch size 64, the wide client performed six local updates per round and the compact client performed seven. Measurements cover training on seen environments. For each participation, we counted the FP32 tensor bytes sent once in each direction. We timed local updates between GPU synchronizations, excluding the first update of each participation from the mean. Peak memory is the maximum allocated GPU memory over all updates, including the first.

\begin{center}
\begin{minipage}{0.96\linewidth}
\small
\refstepcounter{table}\label{tab:profile-stages}
\noindent\textbf{Table~\thetable.} Measured costs per stage. Paired entries give wide and compact values, in that order. A single payload entry applies to both widths. Payload is per client and per direction ($1~\mathrm{MB}=10^6$ bytes). FedVLN uses Stages 1, 2.1, and 3.\par\smallskip
\centering
\setlength{\tabcolsep}{3pt}
\begin{tabular}{@{}lllrrr@{}}
\hline
Method & Stage & Exchanged & Payload (MB) & s/update & Peak (GiB)\\
\hline
FedHVLN & 1   & $E,D$ & 1.387 & 0.399 / 0.509 & 0.775 / 0.629\\
        & 2.1 & Speaker & 30.102 & 0.058 / 0.081 & 0.536 / 0.536\\
        & 2.2 & $G$ & 0.816 & 0.087 / 0.112 & 0.179 / 0.179\\
        & 3   & $D$ & 0.579 & 0.544 / 0.499 & 0.774 / 0.592\\
\hline
FedVLN  & 1   & Listener & 27.826 / 9.998 & 0.347 / 0.457 & 0.645 / 0.515\\
        & 2.1 & Speaker & 30.102 & 0.058 / 0.081 & 0.536 / 0.536\\
        & 3   & Listener & 27.826 / 9.998 & 0.913 / 0.800 & 1.162 / 0.957\\
\hline
\end{tabular}
\end{minipage}
\end{center}

For each of the 61 training clients, we multiplied the two-way payload by its number of participations in each stage and the measured seconds per update by its update count. We used the recorded training schedules for Stages 1, 2.1, and 3 (678, 362, and 2,121 rounds) and reused the Speaker participation and update schedule for the Stage 2.2 projection. The traffic totals include the one-time downloads at stage transitions. FedHVLN receives $E$ and the Speaker before alignment and $G$ before Stage 3. FedVLN receives the Speaker before Stage 3. The projected time counts client-local updates and excludes network transfer and server aggregation. In Stage 3, a FedHVLN update uses generated instructions, while a FedVLN update uses both human and generated instructions.

\begin{center}
\begin{minipage}{0.96\linewidth}
\small
\refstepcounter{table}\label{tab:profile-totals}
\noindent\textbf{Table~\thetable.} Training cost by navigator width. Projected traffic and update time are per-client means over 41 wide or 20 compact clients. Peak memory is the largest value measured for that method and width across stages.\par\smallskip
\centering
\setlength{\tabcolsep}{4pt}
\begin{tabular}{@{}llrrr@{}}
\hline
Width & Method & Two-way traffic (MB) & Local updates (min) & Peak (GiB)\\
\hline
Wide    & FedHVLN & 5,260.4  & 39.1 & 0.775\\
        & FedVLN  & 34,919.5 & 49.5 & 1.162\\
Compact & FedHVLN & 5,345.9  & 51.7 & 0.629\\
        & FedVLN  & 15,392.2 & 60.3 & 0.957\\
\hline
\end{tabular}
\end{minipage}
\end{center}

Speaker training accounted for approximately 81\% of the projected FedHVLN traffic in each width group. Across all stages, a wide FedHVLN client exchanged 15.1\% as many bytes as its matched FedVLN baseline on average. The corresponding figure for a compact client was 34.7\%.
\par\endgroup

\begingroup\revMoveColor
\subsection{Training Loss across Checkpoints}
\label{app:loss}
Figure~\ref{fig:checkpoint} shows checkpoint-binned training losses for the mixed federation and four homogeneous runs. All five traces decrease during training.

\begin{figure}[H]
  \centering
  \includegraphics[width=0.94\linewidth]{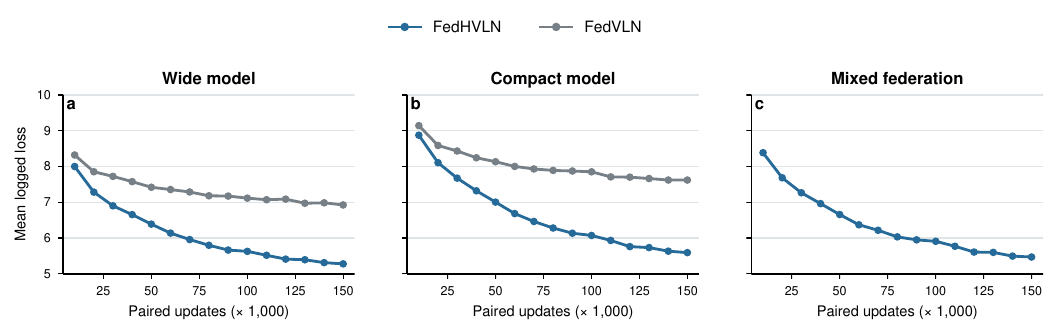}
  \caption{\revMoved{\textbf{Logged training losses for the five seen-validation runs.} Panels a--c show the wide-model, compact-model, and mixed federations. Blue: FedHVLN; gray: FedVLN. Each point averages client-completion training losses within the interval ending at one of 15 scheduled checkpoints. Loss is not a validation metric or a common-scale comparison between methods.}}
  \label{fig:checkpoint}
\end{figure}
\par\endgroup

\fi

\end{document}